\documentclass{svproc}

\usepackage[T1]{fontenc}
\usepackage{graphicx}
\usepackage{booktabs}
\usepackage{amsmath}
\usepackage{xcolor}
\usepackage{url}
\usepackage{placeins}

\providecommand{\orcidID}[1]{\textsuperscript{[#1]}}

\begin{document}
\mainmatter

\title{Visitor Acceptance of a Hybrid Human-AI Walking Tour\thanks{Accepted for publication in Information and Communication Technologies in Tourism 2027 (ENTER 2027), Springer. This is the authors' manuscript as submitted for peer review. It has not undergone editorial or peer review on behalf of the publisher, and the published version differs from it.}}

\author{Mark Bugeja\inst{1}\orcidID{0000-0002-7836-9161} \and Matthew Kenely\inst{2}\orcidID{0009-0006-3417-7260} \and
Matthew Mangion\inst{2}\orcidID{0009-0002-6454-531X} \and Dylan Seychell\inst{3}\orcidID{0000-0002-2377-9833}}
\authorrunning{M. Bugeja et al.}
\institute{Department of Tourism Management, University of Malta, Msida, Malta\\
\email{mark.bugeja@um.edu.mt}
\and SeyTravel Ltd, Msida, Malta\\
\email{\{matthew.kenely,matthew.mangion\}@seytravel.com}
\and Department of Artificial Intelligence, University of Malta, Msida, Malta\\
\email{dylan.seychell@um.edu.mt}}

\maketitle

\begin{abstract}
Conversational technologies are reshaping heritage interpretation, yet field evidence from live guided tours remains scarce. This paper presents an exploratory pilot study of a hybrid human-AI walking tour in Valletta, Malta, in which visitors conversed with large language model (LLM) personas of historical figures alongside a licensed human guide. Post-tour questionnaires (n = 34) measured omnichannel seamlessness, parasocial interaction, narrative transportation, and perceived informational value, all showing strong internal consistency ($\alpha$ = .85--.88). Results reveal a satisfaction-preference paradox. Nearly all visitors (97\%) rated the experience positively, yet a majority (53\%) still preferred purely human-guided tours and only 18\% preferred the hybrid format. Parasocial interaction with the historical persona, not technical seamlessness, was associated with both satisfaction and format preference. The setting constitutes a most likely case. Respondents were predominantly frequent AI users drawn from one of the EU's most AI-adopting populations, suggesting the relational barrier identified here generalises a fortiori to less AI-primed markets. Implications for persona-centred design and for the guiding profession are discussed.
\end{abstract}

\section{Introduction}
Heritage institutions are moving from broadcast models of interpretation, one-way and predetermined narratives, towards dialogic models in which visitors actively shape their experience. Recent design work has proposed frameworks for embedding conversational artificial intelligence (AI) personas of historical figures into immersive heritage experiences, demonstrating strong visitor interest (72.4\% positive) in AI companions alongside concerns that technology might overshadow the artwork or the human interpreter~\cite{kenely2026}. However, that evidence base rests largely on stated intentions, prototypes, and expert opinion. What happens when visitors actually converse with an AI historical persona during a guided tour, sharing the interpretive stage with a professional human guide, remains empirically underexplored.

This paper addresses that gap. It reports an exploratory field pilot of a hybrid tour model in which visitors on guided walking tours of Valletta, a UNESCO World Heritage city, used their own devices to converse with LLM personas of historical figures between stops, while a licensed human guide continued to lead and deliver the tour. Post-tour questionnaires operationalised four theoretical constructs, omnichannel seamlessness, parasocial interaction (PSI), narrative transportation, and perceived informational value, alongside satisfaction, format preference, and perceived effects on engagement with the human guide.

The paper examines a hybrid tour in which a licensed human guide and AI historical personas share the interpretive stage across a single live tour, a configuration that has received little empirical attention. In this setting, visitor acceptance is bounded by a relational rather than a technical barrier. The visitors were satisfied but not converted, and acceptance tracked the relational quality of the AI persona rather than the smoothness of the human-AI handoff. As the pilot ran in Malta, among the EU's most AI-adopting populations, this barrier is likely to hold at least as strongly elsewhere.

\section{Background and Theoretical Framing}

\subsection{From Broadcast to Dialogue in Heritage Interpretation}
Technology-mediated visitor engagement in cultural heritage has evolved from gamified and mobile-mediated exploration~\cite{bugeja2020,bugeja2018} through immersive projection towards conversational systems capable of sustained cultural dialogue~\cite{trichopoulos2023,Trichopoulos2025}. Embodied historical characters powered by large language models can combine documented historical knowledge with personality-driven responses~\cite{pataranutaporn2021}, and design frameworks now exist for integrating such personas into heritage installations while preserving curatorial authority and historical authenticity~\cite{kenely2026}. Evaluations of these frameworks report strong stated interest in AI companions, with visitor concerns centring on technology overshadowing the original artwork and diluting the contemplative atmosphere~\cite{kenely2026}. Yet stated interest is not revealed preference, as the tourism literature has repeatedly documented gaps between intention and behaviour in technology adoption~\cite{tussyadiah2020}. Field deployments in which AI personas operate within a live, human-led service encounter, rather than replacing it or being imagined hypothetically, are the missing evidential layer this study supplies.

\subsection{The Human Guide and Hybrid Service Delivery}
The tour guide occupies a role that is simultaneously informational and relational as an information giver and experience broker~\cite{cohen1985,weiler2015}. Introducing a conversational AI into a guided tour therefore creates a hybrid service encounter in which interpretive labour is divided between human and machine. Whether visitors experience this division as enrichment or as intrusion is an open question with direct implications for the guiding profession, whose members' own perceptions of AI-driven change are increasingly studied through job-threat lenses~\cite{brougham2018,li2019}. The present study measures the visitor side of this dyad, including perceived effects of AI on engagement with the human guide.

\subsection{Constructs and Expectations}
Four constructs frame visitor acceptance of the hybrid format.

\textbf{Omnichannel seamlessness} captures the perceived smoothness of transitions between listening to the human guide and conversing with the AI persona, continuity of context and absence of disconnection, extending the technology-enhanced experience logic of tourism service design~\cite{neuhofer2014}. A na\"ive engineering view predicts seamlessness to be the primary driver of acceptance.

\textbf{Parasocial interaction} (PSI) denotes the sense of reciprocal social presence with a media figure~\cite{horton1956,dibble2016}. Here it is the feeling that the historical persona is aware of the visitor and relates to the human guide as a colleague. Persona-based heritage systems explicitly aim to evoke PSI~\cite{pataranutaporn2021}.

\textbf{Narrative transportation} refers to absorption into a depicted storyworld~\cite{green2000}. This allows the visualising of described events, the mind wandering to the historical period, and the combined human-AI storytelling forming a complete picture.

\textbf{Perceived informational value} captures what the conversational layer added beyond the guide's narration. It reflects whether the AI supplied unique details, and whether the ability to interrogate and cross-check it made the tour content more trustworthy. This taps the verification affordance of the hybrid format rather than trust in the AI as a stand-alone source~\cite{kenely2026}.

Given the exploratory pilot design, no formal hypotheses are tested. Instead, the analysis examines which constructs relate to overall satisfaction and to visitors' preference between purely human-guided and hybrid formats.

\section{The Hybrid Human-AI Tour}

\subsection{Tour Design and Route}
The tour, branded ``The Knights' Legacy'', follows a walking route through the streets of Valletta covering five stops over approximately 90 minutes. Each stop foregrounds a different historical figure connected to the site. The route begins at Parliament House and proceeds to Stop~1 (Pjazza Jean de Valette), where visitors encounter Grand Master Jean de Valette. Stop~2 (Auberge de Castille) features Grand Master Pinto. Stop~3 (St.\ John's Co-Cathedral) introduces Caravaggio. Stop~4 (Courts of Justice, former Auberge d'Auvergne) presents Grand Master La Cassi\`ere. Stop~5 (St.\ George's Square) closes the route with Grand Masters Verdalle and Pinto. Five distinct AI personas were deployed across these stops, namely Jean de Valette, Pinto, Caravaggio, La Cassi\`ere, and Verdalle. The tour's thematic angle applies a deliberately irreverent framing, presenting these historical figures in a less-than-flattering light to offer a darker and more entertaining perspective on the city's history.

Two pilot iterations were conducted in 2026. The first (20 February) was an invited group of university tourism students, of whom nearly half were foreign exchange students ($n = 18$ survey respondents). The second (27 March) was open to the general public, recruited through social media ($n = 16$ respondents). Both tours were led by a single licensed guide working with Colour My Travel, a local Maltese tour operator. Message-activity data (Fig.~\ref{fig:timeline}) show that the five chatbot-equipped stops produced episodic interaction clusters spanning the tour's duration, with the final stop (Verdalle) drawing the least engagement.

\subsection{Conversational AI Personas}
\begin{figure}[tb]
\centering
\includegraphics[width=\textwidth]{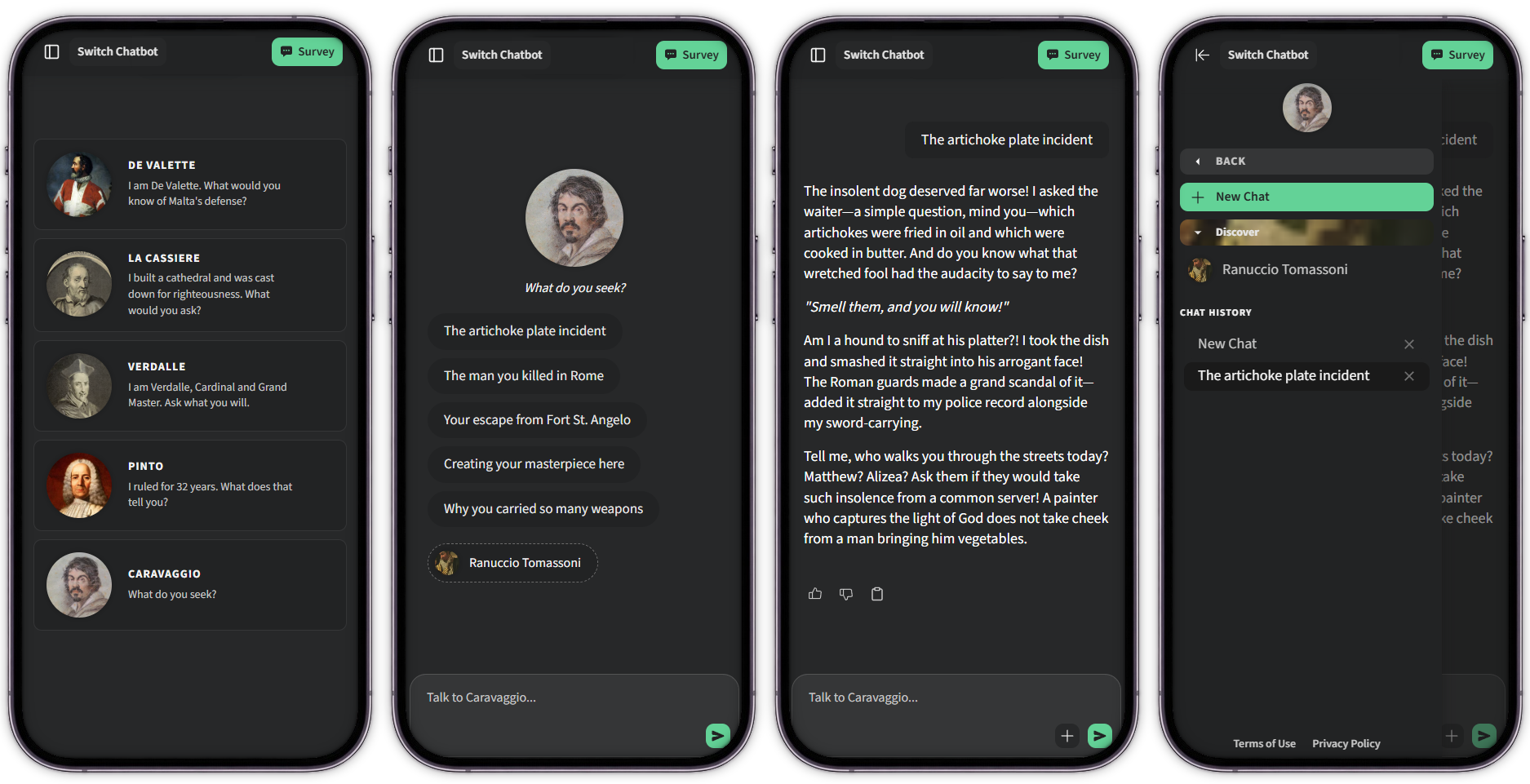}
\caption{Mobile chatbot interface across four views. (a) the persona-selection screen listing all five historical figures, (b) the Caravaggio landing screen with suggested-topic buttons derived from the character's asset ground truth, (c) an in-character conversational exchange with thumbs-up/down feedback controls, and (d) the chat-history sidebar with a ``Discover'' section surfacing related topics. The ``Switch Chatbot'' control and integrated survey link appear persistently across all views. Source: Authors' own.}\label{fig:ui}
\end{figure}

Five first-person historical personas were implemented (Jean de Valette, Grand Master Pinto, Caravaggio, Jean de La Cassi\`ere, and Grand Master Verdalle). Each persona is governed by a structured system prompt rather than a retrieval-augmented generation (RAG) pipeline, and all historical grounding is supplied through the prompt. Each prompt contains a ground-truth facts section (verified events, dates, and relationships), a scope section defining permissible topics and imposing temporal boundaries so a character cannot reference events after its death~\cite{kenely2026}, a personality and voice section, response-length guidance scaling with question complexity, a fallback protocol that redirects out-of-scope questions in character, and cross-referencing rules that let a persona point the visitor to another figure. Factual content was drawn from secondary historical sources and encyclopaedic references. An embedded assets section supplies structured detail on key locations, artefacts, and events, and seeds the suggested conversation starters shown in the interface (Fig.~\ref{fig:ui}).

Visitors accessed the personas on their own devices by scanning a QR code at each stop. The interface (Fig.~\ref{fig:ui}) provides a persona switcher, a character portrait, suggested-topic buttons, and a free-text field. Personas responded in English, and because the underlying model supports multilingual generation, additional languages require minimal change.

\subsection{System Architecture}
The deployment follows the three-layer architecture built upon the work of~\cite{kenely2026}. An application layer (Bubble.io) handles the visitor UI, QR-code routing, and conversation state. An AI engine layer sends each message, together with the full conversation history and the persona's system prompt, to Google \texttt{gemini-2.0-flash} (temperature 0.7, top-$p$ 0.95, top-$k$ 40), and no RAG component is used. A parallel pipeline logs each exchange to the Langfuse analytics platform for token-usage tracking and post-hoc review while preserving visitor anonymity. Data were collected under \texttt{gemini-2.0-flash}, and the system has since migrated to a newer model.

\section{Method}

\subsection{Instrument}
The post-tour questionnaire comprised (i) demographics and prior AI chatbot use, (ii) satisfaction and chatbot-aspect ratings on five-point scales, (iii) categorical items on historical trustworthiness, persona voice, effects on engagement with the human guide, and a five-point bipolar preference item (purely human-guided versus hybrid), and (iv) eleven seven-point Likert items (1 = strongly disagree, 7 = strongly agree) operationalising the four constructs. These were seamlessness (3 items, e.g., ``The transition between the human guide and the AI app felt smooth and uninterrupted''), PSI (3 items, e.g., ``I felt like the historical figure was aware of my presence''), narrative transportation (3 items, e.g., ``The combined storytelling of the guide and the AI created a complete picture in my mind''), and perceived informational value (2 items, e.g., ``Being able to verify/ask the AI questions made me trust the tour content more'').

\subsection{Sample, App Use, and Persona Engagement}

We pooled data from both pilot tours for this analysis. The survey was completed by 34 visitors (18 from Tour~1 and 16 from Tour~2). Table~\ref{tab:demographics} shows the combined profile of the participants, with separate columns for each tour. The survey respondents and app users overlap, but are not identical sets, as 47 unique visitors sent at least one message to a persona, while 34 completed the post-tour questionnaire.

The sample is skewed towards young people (44.1\% aged 18-24) and is majority Maltese (55.9\%), with the remainder representing nine nationalities. The sample is also highly experienced in using AI chatbots, with 64.7\% using them weekly or more and only 5.9\% having never used one. However, the two tours differed in composition, with Tour~1 being younger and more local, so per-tour columns are retained in Table~\ref{tab:demographics} for transparency. Pooling provides statistical power, and the most-likely-case argument (Sect.~\ref{sec:disc}) relies on the pooled sample's high overall AI fluency, which holds across both cohorts.

Visitors exchanged 602 messages in total, consuming approximately 2.77 million tokens at a total inference cost under US\$0.25. As all personas were served by the same model (Google \texttt{gemini-2.0-flash}), the figures below are persona-level, not model-level, comparisons. Engagement was unevenly distributed across personas, with De Valette drawing the most interaction (183 messages), followed by Caravaggio (132) and Pinto (130), while Verdalle drew the least (49). Because the persona order was fixed across both tours, these per-persona differences cannot be fully separated from stop-position effects.

\begin{figure}[tb]
\centering
\includegraphics[width=.8\textwidth]{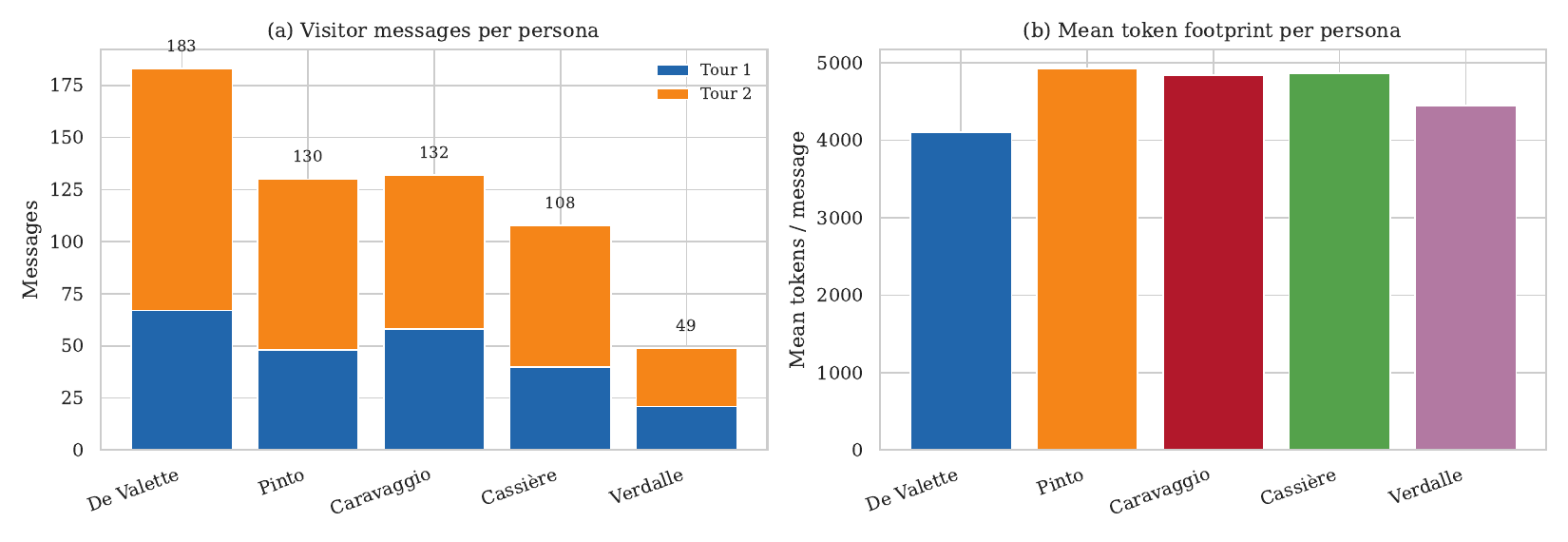}
\caption{App engagement across both tours. (a) visitor messages per persona, stacked by tour, and (b) mean token footprint per message per persona. A single model (\texttt{gemini-2.0-flash}) served all personas. Source: Authors' own.}
\label{fig:engagement}
\end{figure}

\begin{table}[tb]
\centering
\caption{Pooled respondent profile across both pilot tours (N = 34). Malta ranks third in the EU for individual generative AI use, consistent with the high prior-use figures below.}
\label{tab:demographics}
\begin{tabular}{@{}lccc@{}}
\toprule
Characteristic & Tour 1 (n=18) & Tour 2 (n=16) & Pooled \\
\midrule
\textbf{Gender} (F / M) & 14 / 4 & 9 / 7 & 23 / 11 \\
\textbf{Age group} &  &  &  \\
\quad 18-24 & 15 & 0 & 15 (44\%) \\
\quad 25-34 & 1 & 5 & 6 (18\%) \\
\quad 35-44 & 2 & 5 & 7 (21\%) \\
\quad 45-54 & 0 & 2 & 2 (6\%) \\
\quad 55-64 & 0 & 2 & 2 (6\%) \\
\quad 65 or over & 0 & 2 & 2 (6\%) \\
\textbf{Nationality} (Maltese / other) & 11 / 7 & 8 / 8 & 19 / 15 \\
\textbf{Prior AI chatbot use} &  &  &  \\
\quad Never & 0 & 2 & 2 (6\%) \\
\quad Rarely & 1 & 3 & 4 (12\%) \\
\quad Occasionally & 4 & 2 & 6 (18\%) \\
\quad Frequently & 13 & 9 & 22 (65\%) \\
\bottomrule
\end{tabular}
\end{table}

\subsection{Analysis}
Consistent with the pilot's exploratory aim, the analysis focuses on descriptive patterns and construct associations rather than confirmatory hypothesis testing. Internal consistency is assessed with Cronbach's $\alpha$~\cite{cronbach1951} and the Spearman-Brown coefficient for the two-item perceived informational value scale. Construct associations are examined with Spearman's $\rho$.

\section{Results}
\subsection{App usage}
\begin{figure}[tb]
\centering
\includegraphics[width=.9\textwidth]{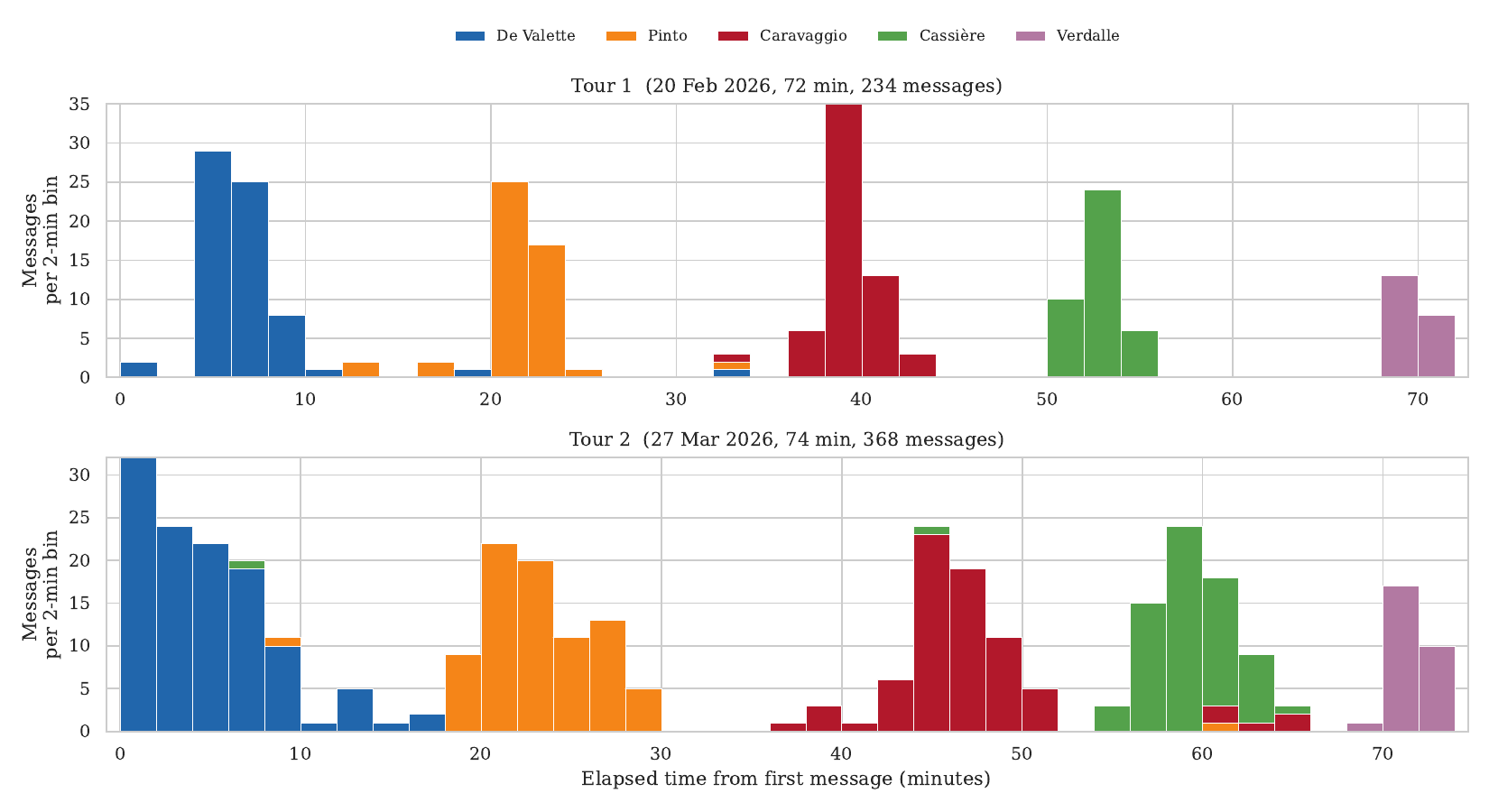}
\caption{Message volume over elapsed tour time (2-minute bins), one panel per tour, coloured by the persona featured at each stop. Activity is concentrated in per-stop clusters. See text for the forward-only usage pattern. Source: Authors' own.}
\label{fig:timeline}
\end{figure}

The route design focused each stop on a historical persona, resulting in episodic message activity (Fig.~\ref{fig:timeline}). Two patterns in visitor behaviour, not dictated by the design, are informative for future implementations. First, engagement was almost exclusively forward-facing. Only four of 555 transitions returned to a previously visited persona, and 91\% (43 of 47 app users) never revisited an earlier figure once the tour progressed, despite the application allowing visitors to reopen earlier conversations at any stop. Visitors thus consumed the conversational layer as a series of self-contained, stop-bound exchanges rather than a persistent companion. Second, engagement breadth was bimodal. 19 of 47 users interacted with all five personas while 14 engaged only a single figure (mean 3.3 distinct personas per user), indicating that those who followed the full route did so in a single forward pass without backtracking. These patterns qualify the notion of an AI companion. Visitors treated the personas as momentary enhancements of each stop rather than relationships developed over the walk, consistent with the AI complementing the immediate moment without displacing the guide's sustained role.

\subsection{Scale Reliability and Descriptives}
\begin{figure}[tb]
\centering
\includegraphics[width=.85\textwidth]{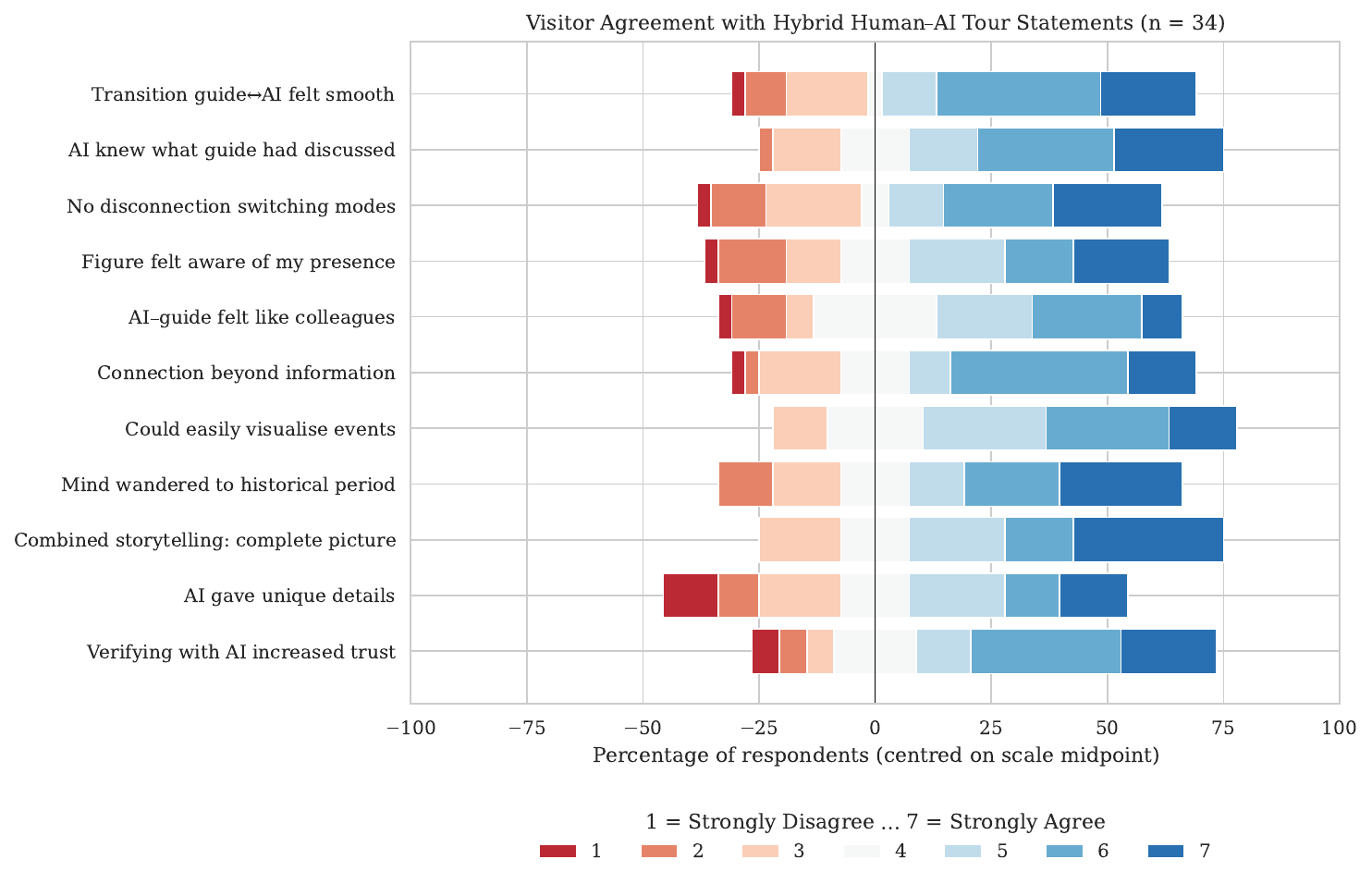}
\caption{Visitor agreement with hybrid human-AI tour statements (n = 34), centred on the scale midpoint. Source: Authors' own.}
\label{fig:likert}
\end{figure}

All constructs showed acceptable-to-strong internal consistency. Seamlessness $\alpha$ = .88, PSI $\alpha$ = .85, narrative transportation $\alpha$ = .88, and perceived informational value Spearman-Brown = .84 ($r$ = .72). Composite means (1--7 scale) were 5.00 (SD = 1.57) for seamlessness, 4.72 (1.48) for PSI, 5.12 (1.37) for narrative transportation, and 4.60 (1.71) for perceived informational value. Figure~\ref{fig:likert} shows item-level agreement across the four blocks. Agreement dominated on every item, strongest for visualisation and combined storytelling, weakest for the AI providing unique details beyond the guide's narration.

Overall satisfaction was high, as 33 of 34 respondents (97.1\%) rated the tour 4 or 5 on the five-point scale ($M$ = 4.41). Trust in the chatbot's historical accuracy was qualified, with only 17.6\% finding it completely trustworthy, 55.9\% ``mostly trustworthy, with minor doubts'', and 26.5\% noticing questionable details. Effects on the human guide were predominantly positive, with nearly half (47.1\%) saying the chatbot made the guide's presentation feel more relevant, against 11.8\% who found it distracting.

\subsection{The Satisfaction-Preference Paradox}
\begin{figure}[tb]
\centering
\includegraphics[width=.9\textwidth]{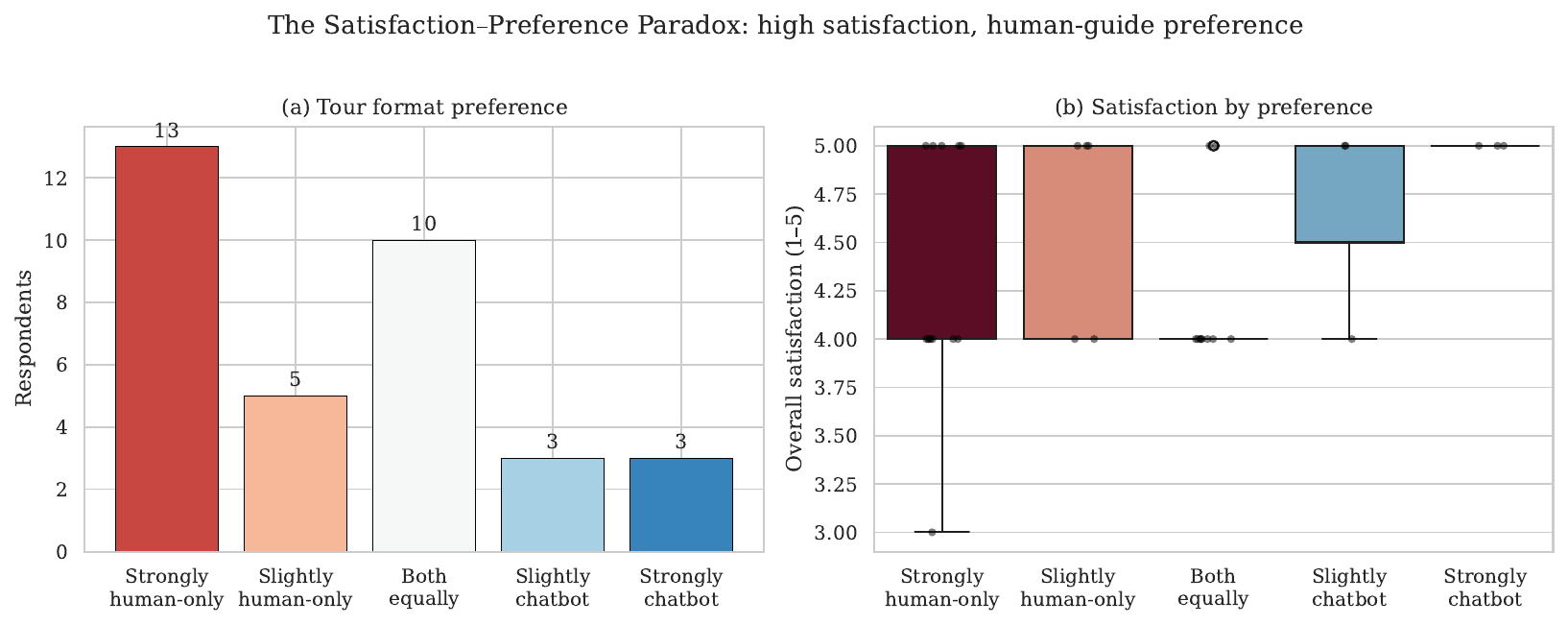}
\caption{(a) Tour-format preference and (b) overall satisfaction by preference group (n = 34). Source: Authors' own.}
\label{fig:paradox}
\end{figure}

Despite near-universal satisfaction, format preference told a different story (Fig.~\ref{fig:paradox}). 52.9\% preferred purely human-guided tours (38.2\% strongly), 29.4\% rated both formats equally, and only 17.6\% preferred tours with the chatbot component. High satisfaction with a hybrid experience did not convert into preference for the hybrid format, and visitors were satisfied but unconverted.

\subsection{What Drives Acceptance}
\begin{figure}[tb]
\centering
\includegraphics[width=.75\textwidth]{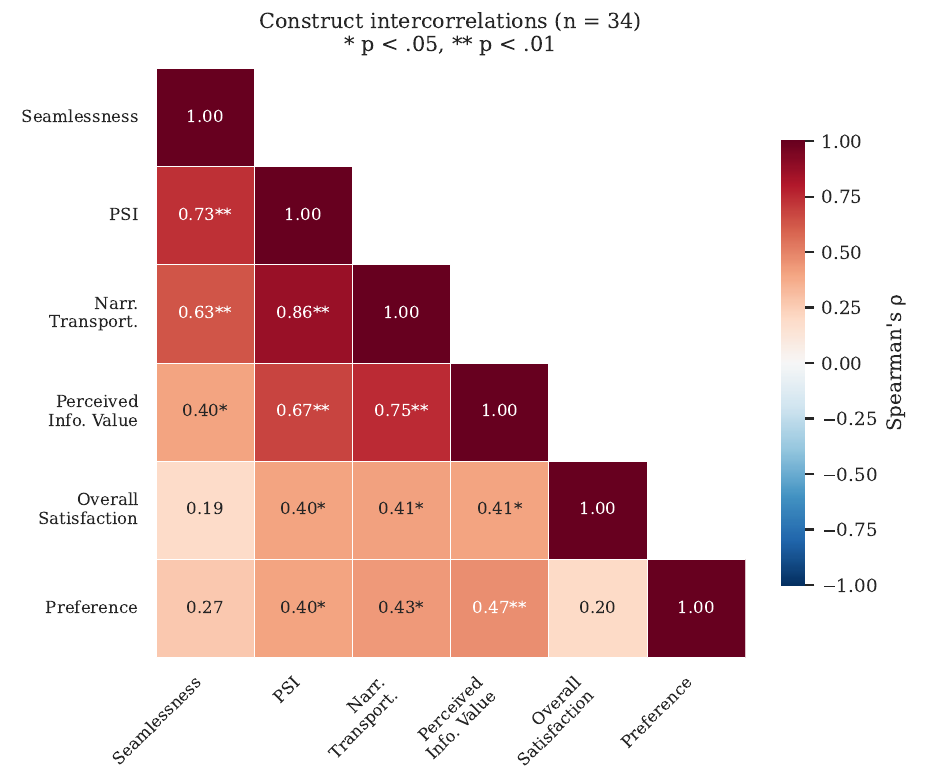}
\caption{Spearman correlations among the four experience constructs, overall satisfaction, and format preference (n = 34). Relational and value constructs (PSI, narrative transportation, perceived informational value) track satisfaction and preference, whereas seamlessness does not. Source: Authors' own.}
\label{fig:corr}
\end{figure}

Construct intercorrelations (Fig.~\ref{fig:corr}) reveal a consistent pattern. PSI ($\rho$ = .40, $p$ = .018), narrative transportation ($\rho$ = .41, $p$ = .017), and perceived informational value ($\rho$ = .41, $p$ = .017) were each associated with overall satisfaction, whereas seamlessness was not ($\rho$ = .19, $p$ = .284). The same pattern held for format preference, where perceived informational value ($\rho$ = .47, $p$ = .005), narrative transportation ($\rho$ = .43), and PSI ($\rho$ = .40) correlated with leaning towards the hybrid format, while seamlessness again did not ($\rho$ = .27, $p$ = .123). The constructs most proximal to relationship and meaning, feeling that the persona was aware of the visitor, that human and AI narrated as colleagues, and that a complete storyworld formed, moved together with acceptance, while the technical smoothness of the handoff did not.

\section{Discussion}\label{sec:disc}
The satisfaction-preference paradox suggests visitors evaluated the hybrid tour on two distinct registers. As an experience it satisfied, which shows that the technology worked, the storytelling landed, and understanding improved. As a format it did not displace the human guide, and when asked to choose, a majority defaulted to the purely human encounter. This is consonant with concerns documented at the design stage, that technology should complement rather than overshadow the human and material core of heritage interpretation~\cite{kenely2026}, and with the guide's irreducibly relational role~\cite{cohen1985,weiler2015}. Notably, the hybrid format appears to have strengthened rather than weakened the human guide for most visitors. Nearly half reported the chatbot made the guide's presentation feel more relevant. The AI did not compete for the relationship, and where it succeeded, it did so by joining it.

That PSI, narrative transportation, and perceived informational value related to acceptance while seamlessness did not carries a direct design implication. Engineering effort in hybrid heritage systems should prioritise the relational and narrative credibility of the persona, its awareness of the visitor, in-character reciprocity, coherent narration with the human guide, and verifiable accuracy, over further optimisation of handoff mechanics. Visitors forgave friction, and they rewarded relationship. The qualified trust ratings (only 17.6\% found the persona completely trustworthy) mark accuracy as the persona attribute with most headroom, reinforcing calls for curator-in-the-loop content validation~\cite{kenely2026,tiribelli2024}.

The findings must be read through the sample of 34 self-selected visitors, the majority Maltese, young, and overwhelmingly AI-fluent, recruited on pilot tours delivered by one guide. No causal claims are warranted, common method variance cannot be excluded, and the preference item captures stated rather than revealed choice. The fixed persona order is a further limitation, because every tour presented the personas in the same sequence, so per-persona engagement and the forward-only usage pattern are confounded with stop position and cannot be cleanly separated in this design. Yet the sample's very unrepresentativeness is analytically informative. Malta ranks among the EU's most AI-adopting populations~\cite{eurostat2025}, and national AI literacy investment further primes receptiveness, and the respondents were additionally disproportionately frequent AI users. If even this population, a most likely case for hybrid acceptance, remains majority attached to the purely human format, the relational barrier identified here is unlikely to be an artefact of AI unfamiliarity and can be expected to bind at least as strongly in less AI-primed visitor markets. The paradox is thus presented not as a Maltese curiosity but as a conservative lower bound on the challenge facing hybrid heritage formats.

\section{Conclusion and Future Work}
This exploratory study of a hybrid human-AI walking tour in a UNESCO World Heritage city reveals a paradoxical finding. Visitors expressed near-universal satisfaction, yet preferred purely human-guided tours, remaining satisfied but unconverted. Acceptance was driven by parasocial connection with the historical persona rather than by the technical seamlessness of the human-AI handoff. The practical lesson for heritage institutions is that a conversational persona earns its place in the tour by relating credibly to the visitor, the story, and the human guide it accompanies, rather than by minimising technical friction.

A central open question is whether the interaction design itself can reshape this relational dynamic. Because acceptance tracked parasocial connection and not seamlessness, alternative modes of interplay between guide and AI, such as voice rather than text, a guide who actively references and responds to the persona, or shared rather than private screens, may strengthen the parasocial bond and shift visitor attitudes towards the hybrid format. Future work will test such designs across a larger number of tours with rotated persona order, which would also resolve the position confound identified above and allow the associational findings reported here to be tested confirmatorily. This work will additionally turn to the supply side and the attitudes of licensed tour guides towards sharing the interpretive stage with AI.

\subsubsection*{Declaration on the use of generative AI.} During the preparation of this work the authors used Claude (Anthropic) for English language editing, for help in writing and checking the analysis scripts, and for drafting support on parts of the text. The authors reviewed and edited all output, verified the analyses against the raw survey and message-log data, and take full responsibility for the content of the publication.

\subsubsection*{Acknowledgements.} This work is part of the project `History in Dialogue: A Collaborative Approach to Heritage Tours with AI Chatbots' (HiD-CATCH), financed by Xjenza Malta for and on behalf of the Foundation for Science and Technology through the FUSION: R\&I Research Excellence Programme.

\bibliographystyle{splncs03}
\bibliography{references}

\end{document}